\documentclass[10pt,twocolumn,a4paper]{article}
\providecommand{\manuscriptroot}{}
\usepackage[T1]{fontenc}
\usepackage[utf8]{inputenc}
\usepackage{lmodern}
\usepackage[a4paper,textwidth=174.625mm,top=22mm,bottom=22mm]{geometry}
\usepackage{graphicx,amsmath,amssymb,booktabs,multirow,longtable,array}
\usepackage{algorithm,algpseudocode,float}
\usepackage[numbers,sort&compress]{natbib}
\usepackage{caption}
\usepackage{microtype}
\usepackage{flushend}
\usepackage{cuted}
\usepackage{titlesec}
\titleformat{\section}{\normalfont\Large\bfseries\raggedright}{\thesection}{0.6em}{}
\titleformat{\subsection}{\normalfont\large\bfseries\raggedright}{\thesubsection}{0.6em}{}
\usepackage{xcolor,xurl}
\usepackage[breaklinks,hidelinks]{hyperref}
\hypersetup{
 pdftitle={SARCache: Controlling Forecast Age in Diffusion Transformers},
 pdfauthor={Ben Gao, Situo Zhang, Yanchao Li, Di Zhang, Jiaqing Xie, Penghui Li, Yeyun Chen, Shijie Wang, Tianfan Fu, Yuqiang Li},
 pdfsubject={Diffusion transformer acceleration through residual caching},
 pdfkeywords={diffusion transformers, residual caching, inference acceleration}
}

\newcommand{\ma}[1]{\left\langle\lvert #1\rvert\right\rangle}
\providecommand{\theHalgorithm}{\arabic{algorithm}}
\date{}

\title{SARCache: Controlling Forecast Age in Diffusion Transformers}
\author{%
 \begin{tabular}{c}
 Ben Gao\textsuperscript{1,2}\quad
 Situo Zhang\textsuperscript{6}\quad
 Yanchao Li\textsuperscript{1,3}\quad
 Di Zhang\textsuperscript{1,4}\quad
 Jiaqing Xie\textsuperscript{1,4}\\[3pt]
 Penghui Li\textsuperscript{2,5}\quad
 Yeyun Chen\textsuperscript{1}\quad
 Shijie Wang\textsuperscript{1}\quad
 Tianfan Fu\textsuperscript{1,3}\quad
 Yuqiang Li\textsuperscript{1}\\[9pt]
 \small\textsuperscript{1}Shanghai Artificial Intelligence Laboratory, Shanghai, China\\
 \small\textsuperscript{2}Institute for Advanced Studies, Wuhan University, Wuhan, China\\
 \small\textsuperscript{3}School of Computer Science, Nanjing University, Nanjing, China\\
 \small\textsuperscript{4}School of Computer Science, Fudan University, Shanghai, China\\
 \small\textsuperscript{5}Shanghai Innovation Institute, Shanghai, China\\
 \small\textsuperscript{6}X-LANCE Lab, School of Computer Science,\\
 \small Shanghai Jiao Tong University, Shanghai, China
 \end{tabular}%
}

\begin{document}
\maketitle
\begin{strip}
\centering
\includegraphics[width=\textwidth]{\manuscriptroot 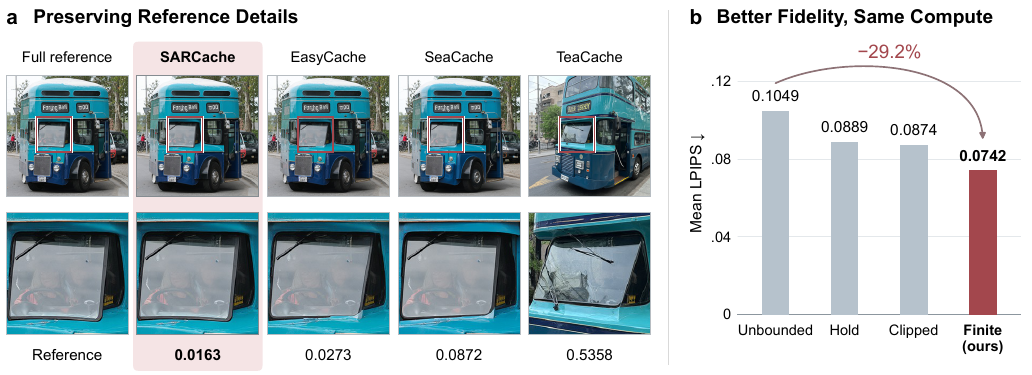}
\captionsetup{hypcap=false}
\captionof{figure}{\textbf{Visual fidelity and controlled prediction.}
\textbf{a,} Image comparisons and magnified details; values are full-image LPIPS.
\textbf{b,} With the same 13 full evaluations, Finite achieves 29.2\% lower mean LPIPS than Unbounded and 15.1\% lower than Clipped.}
\label{fig:teaser}
\label{fig:qualitative}
\captionsetup{hypcap=true}
\end{strip}

\raggedbottom
\begin{abstract}
Reducing inference cost is important for making large diffusion transformers practical, especially when faster generation must preserve the structure and details of the original output. Caching saves computation by reusing intermediate results. Predicting how those results change can improve reuse, but a recent trend may become unreliable before the cache needs to be refreshed. To address this issue, we introduce Staleness-Aware Residual Caching (SARCache), which separates how long to predict from when to recompute. The method predicts the change across the transformer stack for a limited number of steps, then reuses the latest observed change while updating the input projection and output head. With the same 13 full evaluations on Qwen-Image-2.1, a four-step prediction window reduces mean LPIPS by 29.2\% relative to unbounded prediction and 15.1\% relative to a predictor that holds its final forecast. All six paired comparisons across two confirmation schedules favor this policy. System measurements show useful speed--fidelity trade-offs, including $1.85\times$ acceleration at LPIPS 0.0126. Transfer experiments show that the preferred window depends on the model and schedule. These findings support controlling prediction duration separately from cache refresh timing.
\end{abstract}

\noindent{\small\textbf{Project blog:} \href{https://flyben97.github.io/SARCache-blog/}{\texttt{flyben97.github.io/SARCache-blog/}}}\par

\section{Introduction}
Diffusion transformers generate images through repeated evaluations of a large network. Diffusion and score-based models gradually remove noise~\cite{ddpm,scoresde}. Latent diffusion reduces computation by working in a compact image representation~\cite{ldm}, while transformer backbones and flow matching support scalable generation~\cite{dit,sd3,flowmatching}. Neighboring steps often perform similar work. Reusing that work can reduce inference time.

To skip a network evaluation, a caching method can either reuse the most recently computed features or predict the current features from recent changes. Prediction can give a better estimate when those changes follow a consistent pattern. As generation proceeds, however, that pattern may no longer hold. The prediction can then become less reliable than simply reusing the last computed features.

Existing methods address both when to reuse features and how to estimate them. TeaCache, EasyCache and SeaCache use inexpensive signals to decide when a full network evaluation is needed~\cite{teacache,easycache,seacache}. TaylorSeer predicts skipped features~\cite{taylorseer}, while Confidence-Gated Taylor, DiCache and RFC use current features to assess or improve predictions~\cite{cgtaylor,dicache,rfc}. We ask a different question: how long should prediction continue between two full evaluations? A recent trend may become unreliable while the last observed features remain useful. In that case, prediction can stop while reuse continues.

We implement this idea with Staleness-Aware Residual Caching (SARCache). It stores the change made by the transformer stack: the final image-token features minus their input embeddings. We call this difference the \emph{stack residual}. At a reuse step, SARCache adds an estimated residual to the current embeddings and applies the output head. It predicts the residual for a limited number of steps, then returns to the latest observed residual. Reuse continues until a full transformer evaluation updates the cache, a step we call a \emph{refresh}.

We make three contributions. First, we introduce a rule that predicts briefly and then returns to the latest observed residual, with prediction duration controlled separately from refresh timing. Second, we analyze when this return reduces residual error and compare it with holding the final forecast at the same refresh steps. Third, we evaluate speed and fidelity across models and schedules. Qwen benefits from prediction followed by holding, while transfer and video experiments identify settings that favor other policies.

\begin{figure*}[t]\centering
\includegraphics[width=\textwidth]{\manuscriptroot 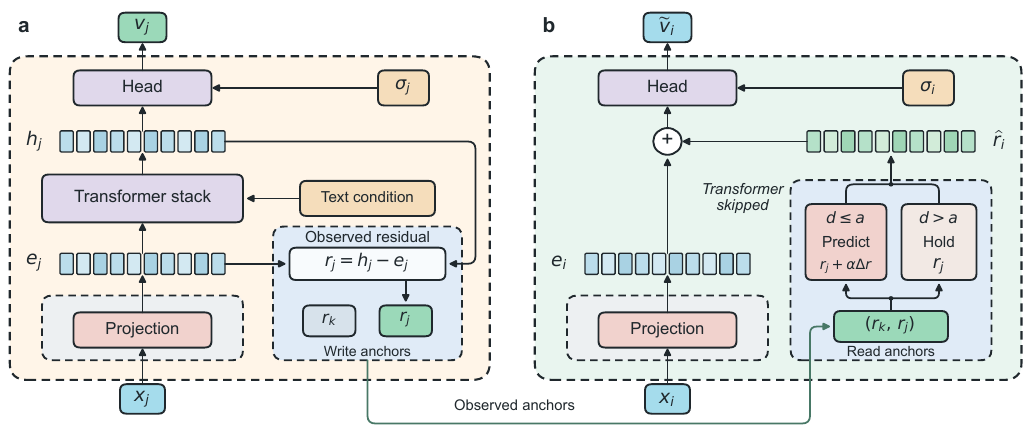}
\caption{\textbf{Full refresh and residual reuse with a finite prediction window.} \textbf{a,} A full evaluation stores the residual across the transformer stack $r_j=h_j-e_j$ and updates the stored residuals (anchors). \textbf{b,} Reuse skips the transformer but recomputes the input projection and head conditioned on the noise level. With two anchors, SARCache predicts $r_j+\alpha\Delta r$ while the age $d=i-j\leq a$, where $\alpha=d/(j-k)$ and $\Delta r=r_j-r_k$. After the horizon, or with only one anchor, it holds $r_j$. Only full evaluations update the anchors. The refresh controller and reuse cap control refresh timing separately. The green connector carries stored anchors.}
\label{fig:method}
\end{figure*}

\section{Related Work}
\paragraph{What to cache.}
Block Caching reuses outputs of network blocks~\cite{blockcache}. DeepCache and Faster Diffusion reuse U-Net features that change slowly between steps~\cite{deepcache,fasterdiffusion}. For transformers, FORA caches attention and feed-forward network outputs~\cite{fora}, Pyramid Attention Broadcast assigns reuse intervals to attention operations~\cite{pab}, and ToCa selects tokens and layers for reuse~\cite{toca}. FasterCache also uses redundancy between guidance branches~\cite{fastercache}. $\Delta$-DiT retains current-input information through cached differences across block groups~\cite{deltadit}. SARCache likewise uses cached differences, but at the level of the whole transformer stack: it stores the stack residual while recomputing the input projection and output head.

\paragraph{When to refresh.}
TeaCache uses an inexpensive measurement of feature change, EasyCache estimates how changes propagate, MagCache models changes in residual magnitude, and First Block Cache uses early-block information~\cite{teacache,easycache,magcache,fbcache}. SeaCache filters the refresh signal to separate content changes from noise~\cite{seacache}. Our image controller follows this principle. Confidence-Gated Taylor checks first-block prediction error and requests full computation when prediction is unreliable~\cite{cgtaylor}. DiCache uses shallow-layer probes to choose reuse steps and combine cached features~\cite{dicache}. RFC uses input--output relationships to improve prediction and estimate when recomputation is needed~\cite{rfc}. These works address both prediction and scheduling. To isolate the prediction rule from refresh scheduling, our controlled tests keep the refresh steps identical across policies. This comparison measures the effect of stopping extrapolation and returning to the latest observation under the same full-evaluation budget.

\paragraph{How to predict.}
TaylorSeer extrapolates features with Taylor expansions~\cite{taylorseer}. FoCa models feature changes with an ordinary differential equation and corrects forecasts using recent observations~\cite{foca}. HiCache uses scaled Hermite polynomials~\cite{hicache}, D2Cache uses second-order changes in model predictions~\cite{d2cache}, and L2P learns timestep-specific linear weights from data~\cite{l2pcache}. HyCa assigns different prediction rules to feature dimensions with different dynamics~\cite{hyca}. The SeaCache implementation in Diffusers also supports residual prediction and a reuse limit~\cite{diffuserscache}. We study a specific choice within this broader design space: stopping extrapolation after a fixed window and returning to the latest observed residual while reuse continues. Our Clipped control holds the final prediction after the same window, allowing us to test the benefit of returning to the observation.

\paragraph{Separating control decisions.}
Recent Frequency-Step Cache separates scheduled full synchronization from intermediate repair in autoregressive video diffusion~\cite{fsc}. Its repair can recompute selected tokens or full steps. SARCache separates refresh timing from the duration of residual extrapolation. Ending extrapolation switches to residual holding without requesting a full evaluation. This distinction matters when comparing the mechanisms and their computational costs.

\paragraph{Other routes to faster generation.}
DDIM, EDM, DPM-Solver and UniPC improve sampling~\cite{ddim,edm,dpmsolver,dpmsolverpp,unipc}, while progressive distillation and consistency models reduce the number of model evaluations through training~\cite{progressivedistillation,consistency,lcm}. DistriFusion and AsyncDiff use cached information to support parallel execution~\cite{distrifusion,asyncdiff}. Our experiments retain the image sampler and model and measure agreement with the uncached output for the same prompt and seed, following SeaCache~\cite{seacache}. The main experiments separate calibration from test prompts.

\section{Method}
\label{sec:method}
\subsection{Reusing the residual, updating the current state}
SARCache replaces the expensive transformer stack with an estimated residual while keeping the input projection and output head active (Fig.~\ref{fig:method}). At step $i$, let $x_i$ be the image latent, a compressed image representation. The input projection maps it to embeddings $e_i=E_\theta(x_i)$, and a full transformer evaluation produces the final image-token features $h_i$. We store their difference and compute the model output:
\begin{equation}
 r_i=h_i-e_i,\qquad v_i=H_\theta(e_i+r_i,\sigma_i),
 \label{eq:residual}
\end{equation}
The output head $H_\theta$ maps the reconstructed features to the model output using the current noise level $\sigma_i$. The transformer features $h_i$ also depend on the text prompt, which is omitted from the notation. Thus, $r_i$ represents the change made by the transformer stack.

At a reuse step, the stack is replaced by an estimated residual $\widehat r_i$:
\begin{equation}
 \widetilde v_i=H_\theta\big(E_\theta(x_i)+\widehat r_i,\sigma_i\big).
 \label{eq:reuse}
\end{equation}
Even when the residual is held fixed, the output changes with the current latent and noise level. For the image models, the resulting output enters the same Euler sampling step as in the uncached model,
\begin{equation}
 x_{i+1}=x_i+(\sigma_{i+1}-\sigma_i)\widetilde v_i.
 \label{eq:euler}
\end{equation}
The sampling steps remain unchanged. The video adapter retains its native multistep solver.

\subsection{Limiting the forecast horizon}
The two most recent full evaluations show how the residual has changed. Let $k<j<i$ be their step indices and the current step. These observed residuals are the prediction \emph{anchors}. Linear prediction extends their change $r_j-r_k$ in proportion to the elapsed steps. SARCache uses this prediction only within a window (or horizon) of $a$ steps:
\begin{equation}
 \widehat r_i=\begin{cases}
 r_j+\dfrac{i-j}{j-k}(r_j-r_k), & i-j\leq a,\ k\text{ exists},\\[3pt]
 r_j, & \text{otherwise}.
 \end{cases}
 \label{eq:adaptive}
\end{equation}
The forecast age $d=i-j$ is the number of sampling steps since the latest refresh. Once $d>a$, SARCache returns to the observed residual $r_j$. Only full evaluations update the anchors; predicted values never replace them.

We compare four policies: \textbf{Hold} always reuses the latest observed residual ($a=0$); \textbf{Unbounded} predicts throughout the reuse interval ($a=\infty$); \textbf{Finite}, our rule, predicts for $a$ steps and then returns to the observation; and \textbf{Clipped} holds its final prediction after $a$ steps. We test $a\in\{0,1,2,3,4,\infty\}$, fixed for each configuration. The reuse cap $q$ limits consecutive skipped evaluations. If $0<q\leq a$, a refresh occurs before Finite can return to holding.

\subsection{Choosing when to refresh}
The window controls how to use the cache between refreshes. A separate controller decides when to refresh. Following SeaCache~\cite{seacache}, it first applies a frequency-domain filter to the image latent, giving $z_i=\mathcal W_{\sigma_i}(x_i)$, then measures the relative change from the previous step:
\begin{equation}
 d_i=\frac{\ma{z_i-z_{i-1}}}{\ma{z_{i-1}}+\epsilon},
 \label{eq:sea}
\end{equation}
Here $\ma{\cdot}$ is the mean absolute value and $\epsilon$ is a small constant that stabilizes the denominator. This filtered signal is used only for the refresh decision; the cached residual is unchanged.

The controller adds these changes over successive steps and requests a full evaluation when their sum exceeds $\delta$. A refresh resets the sum. The first $w$ steps, called \emph{warmup}, use full evaluations to initialize the anchors. An empty cache, the final sampling step, or $q$ consecutive reuse steps also forces a refresh; $q=0$ disables this cap. The indicator is updated at every step. The supplement gives the filter and an alternative controller that weights input changes by an estimated output-to-input change ratio~\cite{easycache}.

A refresh computes the full model output at the current latent. It removes the approximation at that step, but the latent still carries errors from earlier reuse steps. To study prediction separately from refresh decisions, our controlled experiments use the same fixed refresh positions for every policy.

\subsection{When should prediction stop?}
\label{sec:theory}
We first compare the residual estimates at the same current latent and with the same anchors. Let $d=i-j$ be the age since refresh, $v=(r_j-r_k)/(j-k)$ the historical change per step, and $u=r_i^\star-r_j$ the actual change from the latest anchor. Here $r_i^\star$ is the full residual at the current latent. Each estimate is $r_j+bv$: holding uses $b=0$, Unbounded uses $b=d$, and Clipped uses $b=a$ after its window.

\paragraph{Proposition 1 (criterion for returning to the observation).}
For any $b>0$, the difference in squared Euclidean residual error is
\begin{equation}
 \|u-bv\|_2^2-\|u\|_2^2
 =b^2\|v\|_2^2-2b\langle u,v\rangle.
 \label{eq:return-criterion}
\end{equation}
Expanding the squared norm gives the identity above. At $d>a>0$, Finite has no larger local error than Clipped or Unbounded if $2\langle u,v\rangle\leq a\|v\|_2^2$. The inner product measures how closely the actual change follows the historical trend. A continuing trend favors prediction; a small change or a reversal favors returning to the observation.

\paragraph{Corollary 1 (uncertainty after the window).}
If the available information is only $\|u\|_2\leq R$, then for $b\geq0$,
\begin{equation}
 \sup_{\|u\|_2\leq R}\|u-bv\|_2=R+b\|v\|_2.
 \label{eq:worst-case}
\end{equation}
The triangle inequality gives this bound, reached at $u=-Rv/\|v\|_2$ for $v\ne0$. Holding minimizes the worst-case error when the size of the change is bounded but its direction is unknown. This motivates discarding an unreliable trend; experiments determine how long prediction remains useful.

\paragraph{Proposition 2 (when the window is inactive).}
With identical initial states, deterministic computation and a fixed refresh schedule, Finite, Clipped and Unbounded generate identical trajectories if every reuse age satisfies $d\leq a$. At each such step their estimates coincide, and induction preserves equal states and anchors. The same result holds with an identical deterministic controller and a positive reuse cap $q\leq a$. Consequently, testing the return to holding requires reuse steps beyond $a$.

These results explain the error at a single step and when the policies are equivalent. Final image fidelity also depends on the output head and all later sampling steps. Section~\ref{sec:mechanism} examines this connection experimentally, and the supplement derives how residual errors propagate through Euler sampling.

\subsection{Image and audio--video adapters}
For image generation, the adapters reconstruct the image-token features and apply the current output head. Each step uses a single denoising branch, with guidance set to 1 for Qwen and 0 for Krea according to their model-specific conventions.

For H3, the residual covers tokens representing both audio and video. Reuse reconstructs these tokens before the native output layers, preserving the solver history and audio conversion. SARCache-H3 and Sea-H3 share a controller based on timestep-conditioned features from the first transformer block. A three-dimensional SEA filter processes the video features over time and space; the audio features remain unfiltered. Changes in each stream accumulate separately, and either stream can trigger a joint refresh.

\section{Experiments}
\label{sec:experiments}
\subsection{Setup}
\label{sec:protocol}
We first compare generation speed and agreement with the uncached output, then test prediction policies at identical refresh steps. The image models are Qwen-Image-2.1 (Qwen) and Krea-2 (Krea); 1024 and 2048 denote their output resolutions. MiniMax-H3 is used for an exploratory audio--video evaluation~\cite{qwen21,krea2,minimaxh3,comfyh3}. The supplement gives the sampling settings.

\paragraph{Data and experimental design.}
For the cross-model comparison, calibration prompts select configurations that remain fixed during testing. Groups A and B denote the calibration groups for nominal $2\times$ and $2.5\times$ acceleration. Qwen-1024 uses 200 test prompts with three seeds; Qwen-2048 and Krea each use 100 prompts with three seeds. Image prompts come from custom subsets of PartiPrompts~\cite{partiprompts}, GenEval~\cite{genevalprompts} and authored examples. Video prompts come from VBench sources~\cite{vbenchprompts,vbench2} and authored examples.

To examine the trade-off between speed and fidelity, we test five parameter settings, or \emph{operating points}, for each of SARCache, SeaCache, TeaCache, EasyCache and a second-order Taylor output predictor on Qwen-1024. The 15,000 runs use the same 200 test prompts and three seeds as the cross-model comparison. Calibration subsets of 8 and 24 prompts select thresholds. SARCache uses warmup $w=8$, reuse cap $q=6$ and window $a=3$. Taylor varies the number of full evaluations on fixed schedules. All methods use the same model and sampler, with bfloat16 precision on an H200 GPU.

For the fixed-schedule Qwen experiments, a label such as $g4$ specifies the maximum number of consecutive reuse steps between full transformer evaluations. Thus, $g4$ and $g8$ allow up to four and eight reuse steps. Including eight initial full evaluations and a final-step evaluation, they require 16 and 13 full evaluations over 40 sampling steps. The window $a$ separately controls prediction within each reuse interval. The supplement lists the exact refresh positions.

For the controlled prediction experiment, 80 development prompts select the horizons. A confirmation set of 80 prompts, with seeds 0 and 1, tests the selected policies without retuning. Two confirmation prompts overlap with development data. The primary analysis includes all 80 prompts, and a sensitivity analysis excludes the two overlapping prompts.

\paragraph{Metrics and uncertainty.}
Each generated image is compared with the uncached image for the same prompt and seed, using RGB values at the original resolution. LPIPS measures perceptual difference~\cite{lpips}, SSIM measures structural similarity~\cite{ssim}, and PSNR measures agreement at the pixel level. Lower LPIPS and higher SSIM or PSNR indicate closer agreement. Request time includes preparation, denoising and decoding, but excludes model loading, media writing and evaluation. Speedup is mean reference time divided by mean method time.

We estimate uncertainty by resampling prompts with replacement 10,000 times, keeping each prompt's seeds together. Holm correction~\cite{holm1979} adjusts the six LPIPS tests for multiple comparisons. Confirmation statistics use paired LPIPS measurements rounded to five decimal places. The supplement explains the effect of rounding and the sensitivity analysis.

\subsection{System speed and reference fidelity}
\begin{table*}[t]
\centering\fontsize{9}{11}\selectfont
\caption{\textbf{Cross-model comparison on held-out prompts.} Means over 200 prompts with three seeds for Qwen-1024 and 100 prompts with three seeds for each other setting. Speedup is relative to the uncached full reference. PSNR uses RGB. A/B group configurations by calibration target.}
\label{tab:frozen-images}
\renewcommand{\arraystretch}{1.12}
\setlength{\tabcolsep}{4.3pt}
\begin{tabular*}{\textwidth}{@{\extracolsep{\fill}}llrrrrrrrrr@{}}\toprule
& & \multicolumn{3}{c}{Qwen-1024} & \multicolumn{3}{c}{Qwen-2048} & \multicolumn{3}{c}{Krea-1024}\\
\cmidrule(lr){3-5}\cmidrule(lr){6-8}\cmidrule(lr){9-11}
Method & Band & Speedup$\uparrow$ & LPIPS$\downarrow$ & PSNR$\uparrow$ & Speedup$\uparrow$ & LPIPS$\downarrow$ & PSNR$\uparrow$ & Speedup$\uparrow$ & LPIPS$\downarrow$ & PSNR$\uparrow$\\\midrule
\textbf{SARCache} & \multirow{4}{*}{A} & $1.79\times$ & 0.0115 & 38.85 & $2.06\times$ & 0.0261 & 36.20 & $2.13\times$ & 0.0492 & 33.71\\
SeaCache &  & $1.91\times$ & 0.0225 & 35.33 & $1.96\times$ & 0.0247 & 37.33 & $2.01\times$ & 0.0486 & 33.72\\
TeaCache &  & $2.02\times$ & 0.2161 & 20.56 & $1.91\times$ & 0.1756 & 22.19 & $2.04\times$ & 0.1176 & 28.66\\
EasyCache &  & $1.93\times$ & 0.0235 & 34.25 & $2.01\times$ & 0.0275 & 34.57 & $2.00\times$ & 0.0752 & 31.65\\
\midrule
\textbf{SARCache} & \multirow{4}{*}{B} & $2.53\times$ & 0.0496 & 31.33 & $2.41\times$ & 0.0693 & 32.00 & $2.54\times$ & 0.0570 & 32.95\\
SeaCache &  & $2.50\times$ & 0.0435 & 31.23 & $2.58\times$ & 0.0665 & 31.36 & $2.49\times$ & 0.0455 & 34.68\\
TeaCache &  & $2.61\times$ & 0.2926 & 18.47 & $2.72\times$ & 0.2550 & 19.81 & $2.50\times$ & 0.1624 & 26.41\\
EasyCache &  & $2.59\times$ & 0.0544 & 30.60 & $2.63\times$ & 0.0659 & 30.93 & $2.61\times$ & 0.3481 & 26.58\\
\bottomrule\end{tabular*}
\vspace{3pt}\parbox{\textwidth}{\fontsize{8}{10}\selectfont Full-reference times: 6.303, 36.853, and 17.647\,s, respectively. Some selections fall outside their target timing bands. Speedups are ratios of the reported mean times. Selection details are in Supplementary Sec.~B.2.}
\end{table*}

\paragraph{Performance across models.}
Table~\ref{tab:frozen-images} shows different speed--fidelity trade-offs across models and settings. At Qwen-1024 A, SARCache has much lower LPIPS than SeaCache but takes slightly longer. At B, their runtimes are close and SeaCache has lower LPIPS. At Qwen-2048 A, SARCache is faster but has slightly higher LPIPS; at Krea B, SeaCache has lower LPIPS. We therefore examine several operating points to show how this trade-off changes with acceleration.

\begin{figure*}[t]\centering
\includegraphics[width=\textwidth]{\manuscriptroot 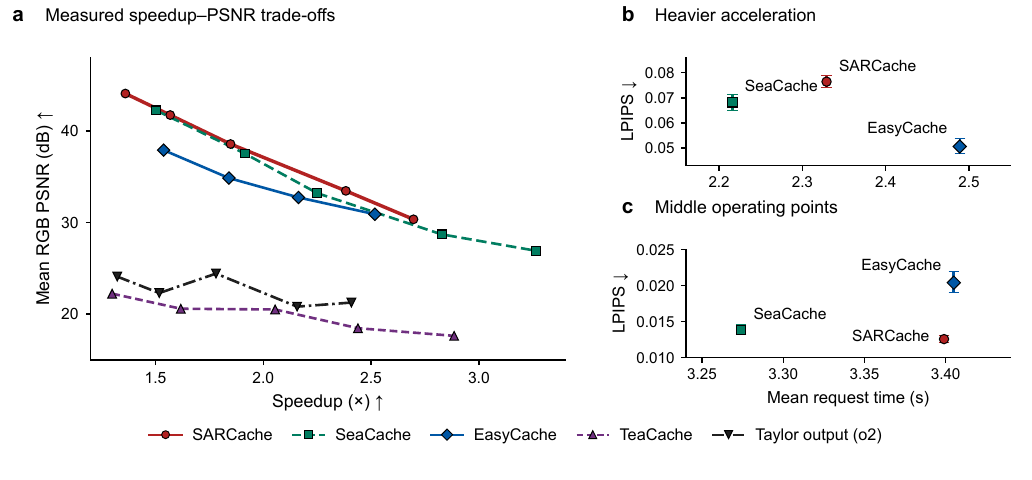}
\caption{\textbf{Qwen-Image-2.1 speed and fidelity at 1024 resolution.} \textbf{a,} Mean RGB PSNR versus measured speedup over each implementation's uncached baseline for five methods, showing the 24 configurations with finite PSNR in the 25-point study. Each uses 200 prompts and three seeds. Lines connect measured points as visual guides. PSNR intervals are unavailable. \textbf{b,c,} Local views of heavier and middle operating points, showing mean LPIPS against measured request time. Vertical bars show 95\% LPIPS intervals. Each panel uses its own axis ranges.}
\label{fig:performance}
\end{figure*}

\paragraph{Five operating points per method.}
Figure~\ref{fig:performance} shows a useful balance at moderate acceleration. SARCache reaches LPIPS 0.0126 at $1.85\times$ speedup, with lower LPIPS than EasyCache at nearly the same runtime. A nearby SeaCache setting is faster but has slightly higher LPIPS. At another pair of settings, SARCache is 5.4\% faster than SeaCache and improves PSNR by 0.253\,dB, while LPIPS favors SeaCache. The pixel-level and perceptual metrics therefore capture different aspects of similarity to the reference.

Under heavier acceleration, SARCache's shorter runtime comes with a larger LPIPS penalty than EasyCache. TeaCache and the second-order Taylor output predictor have higher LPIPS over this grid. All five SeaCache configurations miss their calibration targets, and test runtimes fall outside the time-ratio tolerance for five SeaCache and two TeaCache points. Comparisons therefore use actual measured runtimes. The setting $q=6>a=3$ allows a return to holding, although its activation frequency is not measured. This evaluation measures reference fidelity and does not include CLIP scores.

\begin{table*}[t]\centering\small
\caption{\textbf{Qwen confirmation at identical refresh positions.} LPIPS difference (Finite minus comparator), with negative values favoring Finite. Intervals are 95\% prompt-cluster bootstrap intervals, and $p_{\rm H}$ applies Holm adjustment across all six tests. Each mask has 80 prompts and two seeds. Statistics use paired LPIPS measurements rounded to five decimal places.}\label{tab:confirmation}
\renewcommand{\arraystretch}{1.12}
\setlength{\tabcolsep}{5pt}
\begin{tabular*}{\textwidth}{@{\extracolsep{\fill}}lrrcrrc@{}}\toprule
 & \multicolumn{3}{c}{$g4$: $a=3$, 16 full calls} & \multicolumn{3}{c}{$g8$: $a=4$, 13 full calls}\\
\cmidrule(lr){2-4}\cmidrule(lr){5-7}
Comparator & $\Delta$ & 95\% CI & $p_{\rm H}$ & $\Delta$ & 95\% CI & $p_{\rm H}$\\\midrule
Hold & -0.0099 & [-0.0116, -0.0085] & 0.0006 & -0.0147 & [-0.0161, -0.0134] & 0.0006\\
Unbounded & -0.0027 & [-0.0037, -0.0017] & 0.0006 & -0.0307 & [-0.0334, -0.0279] & 0.0006\\
Clipped & -0.0012 & [-0.0020, -0.0004] & 0.0031 & -0.0132 & [-0.0149, -0.0114] & 0.0006\\
\bottomrule
\end{tabular*}\end{table*}

\begin{figure*}[t]\centering
\includegraphics[width=\textwidth]{\manuscriptroot 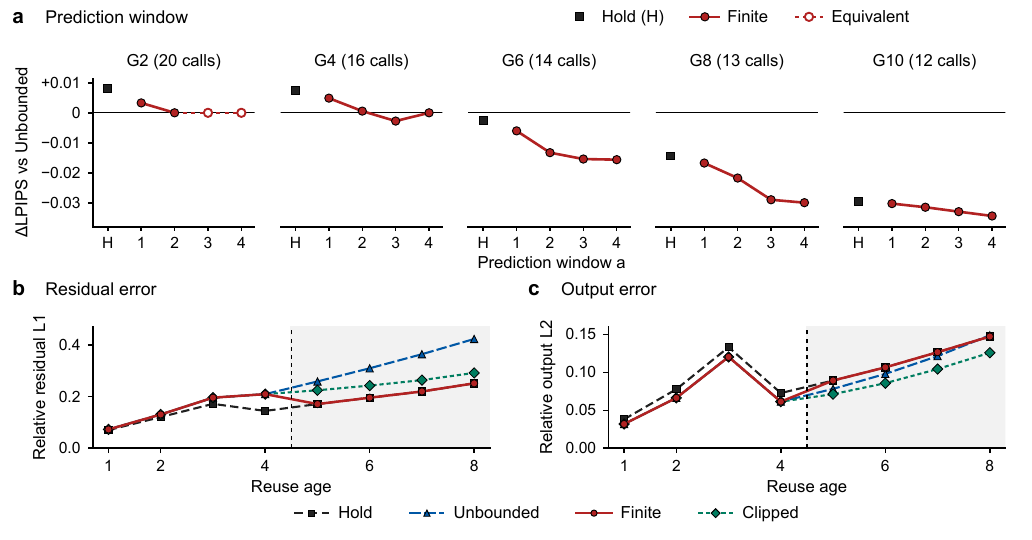}
\caption{\textbf{Forecast horizon and local approximation error.} \textbf{a,} Development mean LPIPS relative to Unbounded, using 80 prompts and two seeds per refresh schedule. Panels share a scale. Negative values indicate lower LPIPS than Unbounded. Black squares (H) show Hold, filled red circles show measured finite windows, and the zero line denotes Unbounded. For $g2$, hollow red circles and dashed segments mark $a=3,4$ as analytic equivalents of $a=2$ (Proposition 2). Parentheses in the titles give full-evaluation counts. \textbf{b,c,} Relative residual L1 and output L2 errors on the Hold trajectory under $g8$, weighted by observed step counts. Shading marks ages beyond $a=4$. These descriptive means combine differences in age, phase and anchor spacing. The supplement shows both sampling trajectories and the step counts for each phase. Diagnostic time is excluded from speed measurements.}
\label{fig:mechanism}
\end{figure*}

\paragraph{Preserving local structure.}
Figure~\ref{fig:qualitative}a illustrates differences around the bus windscreen. SARCache preserves the reference border, wiper and visible interior closely. EasyCache changes the window contour, SeaCache changes the framing and interior, and TeaCache alters the overall geometry. The example was selected to illustrate favorable SARCache differences against SeaCache and TeaCache. It provides a qualitative comparison; exact comparator configurations and runtimes are unavailable.

\subsection{The effect of limiting prediction age}
\label{sec:mechanism}
\paragraph{Comparison at identical refresh steps.}
We now compare Hold, Unbounded, Finite and Clipped at identical refresh steps. Finite and Clipped use the same prediction window and differ only after it ends: Finite returns to the latest observation, while Clipped keeps the final forecast. For Clipped, $i-j$ in the prediction formula is replaced by $\min(i-j,a)$. Each policy evolves its own latent states and updates its anchors at the scheduled full evaluations.

The development set selects $a=3$ for $g4$ (16 full evaluations) and $a=4$ for $g8$ (13 full evaluations). All six paired confirmation comparisons favor Finite (Table~\ref{tab:confirmation}). Under $g8$, mean LPIPS is 29.2\% lower than Unbounded and 15.1\% lower than Clipped. Excluding the two prompts that overlap with development data leaves all six confidence intervals below zero and all adjusted probabilities below 0.01.

The comparison with Clipped shows that returning to the observation helps beyond simply stopping further extrapolation. The improvement holds on average, but Finite has higher LPIPS in 64 of 160 pairs under $g4$ and 12 under $g8$. Across development schedules (Fig.~\ref{fig:mechanism}a), the best tested policy changes from equivalent $a\geq2$ choices at $g2$ to $a=3$ at $g4$ and $a=4$ at longer reuse intervals. Four is the largest finite window tested. These schedules change both the gaps between refreshes and their positions within sampling.

The development results agree with Proposition 2. At $g2$, window 2 and Unbounded have equal mean LPIPS, SSIM and PSNR at the reported precision; at $g4$, window 4 and Unbounded also coincide. A window ablation must therefore include reuse steps beyond the window to distinguish these policies.

\paragraph{Why local error and image fidelity can differ.}
To connect residual prediction with image fidelity, we compare all four estimates at the same current latent and with the same anchors. Hold and Unbounded generate the sampling trajectories used for this comparison, called \emph{carriers}. At selected steps, an extra full evaluation supplies the reference without changing the trajectory. Residual L1 error sums absolute feature differences, while output L2 error uses the Euclidean norm; both are normalized by the corresponding reference magnitude. The diagnostic uses 16 development prompts, two seeds, two schedules and two carriers: 128 trajectories and 3,264 reuse steps.

Under $g8$, Finite lowers relative residual L1 error but slightly increases relative output L2 error on both carriers. A smaller residual error can produce a larger output error because the output head amplifies some feature directions more than others. This also differs from the absolute residual L2 error analyzed in Section~\ref{sec:theory}. Later sampling steps further affect the final image. Prediction is less accurate early in sampling and more useful during much of the later phase, suggesting that prediction windows could also be adapted to sampling phase.

\paragraph{Transfer and video diagnostics.}
To test transfer to another image model, we apply the same $a=3$ window to Krea on 40 prompts and two seeds. Under $g8$, Finite improves over Hold but has higher LPIPS than Clipped and Unbounded. Clipped also has the lowest mean under $g4$. These aggregate results show that the preferred window depends on the model; prompt-selection details are given in the supplement.

The audio--video model H3 favors Hold under both tested refresh schedules, each using eight full evaluations. Under $g4$, all 80 paired LPIPS values for window 4 and Unbounded coincide, as predicted by Proposition 2. A separate H3 system evaluation uses 200 prompts, one seed and mixed video encodings.

\subsection{Runtime and memory}
\par\medskip\noindent\begin{minipage}{\columnwidth}\centering\small
\captionsetup{hypcap=false}\captionof{table}{\textbf{Qwen-1024 runtime.} Mean request times measured at request boundaries and cache-operation fractions from separate instrumented runs. Each row and protocol has 160 observations across prompts, seeds and repetitions.}\label{tab:cost}
\renewcommand{\arraystretch}{1.12}
\setlength{\tabcolsep}{3.5pt}
\begin{tabular*}{\columnwidth}{@{\extracolsep{\fill}}lrrr@{}}\toprule
Configuration & Request (s) & Full calls & Ops / denoise\\\midrule
Full & 6.270 & 40.0 & 0.06\%\\
SARCache A & 3.521 & 21.9 & 0.97\%\\
SARCache B & 2.473 & 15.0 & 1.47\%\\
SeaCache A & 3.276 & 20.1 & 0.10\%\\
EasyCache A & 3.252 & 20.2 & 0.67\%\\\bottomrule
\end{tabular*}\end{minipage}\par\medskip

We next measure the overhead of maintaining and using the cache. The Qwen cost experiment uses 16 calibration prompts, two seeds and five repetitions per configuration and timing protocol (Table~\ref{tab:cost}). Cache operations account for about 1--1.5\% of denoising time, including work performed during reuse. Timing variation combines differences across prompts, seeds and repetitions. Peak allocated GPU memory rounds to 36.86\,GiB for both the uncached model and SARCache, so it does not resolve the extra cache storage. The experiment uses the A/B settings in Table~\ref{tab:frozen-images}; the supplement gives the measurement details.

\section{Discussion}
The main finding is that prediction can stop before reuse needs to end. Qwen benefits from predicting briefly and then returning to an observed residual. The comparison with Clipped shows that this return matters, beyond simply stopping further extrapolation. Proposition 1 explains the local trade-off: prediction helps when the current residual change follows the historical trend, while holding can help when that trend weakens or reverses. Corollary 1 supports holding when the direction of change is unknown.

The best window depends on the model and refresh schedule. If the reuse cap is shorter than the window, the cache refreshes before the return to holding can occur (Proposition 2). Krea favors other policies under the tested schedules. Model structure, sampling method and refresh positions all affect how useful an old trend remains. This supports controlling prediction duration separately from the controller's refresh decisions.

The experiments measure agreement with the uncached sampler. Broader comparisons under a common protocol, prompt-adherence evaluation and human-preference studies would help assess the method's generality. Confirmation statistics are limited by measurement rounding, and the selected qualitative examples do not quantify typical performance. The video system evaluation uses one seed and mixed video encodings; multiple seeds and consistent encoding would strengthen conclusions about joint generation.

\section{Conclusion}
SARCache controls prediction duration separately from cache reuse. It predicts the residual for a limited number of steps, then returns to the latest observation while continuing to compute the current input projection and output head. Our analysis explains when this return reduces local error and when the refresh schedule makes the policies equivalent. Qwen experiments support the rule at identical full-evaluation budgets, while transfer and video results show that its benefits depend on the model and schedule.

\section*{LLM Usage Statement}
LLMs assisted with writing, literature review, metadata organization, and analytical derivations.

\bibliographystyle{unsrtnat}
\bibliography{references}
\flushcolsend
\clearpage
\onecolumn
\suppressfloats[t]
\appendix
\setcounter{figure}{0}
\setcounter{table}{0}
\setcounter{algorithm}{0}
\setcounter{equation}{0}
\renewcommand{\thefigure}{S\arabic{figure}}
\renewcommand{\thetable}{S\arabic{table}}
\renewcommand{\thealgorithm}{S\arabic{algorithm}}
\renewcommand{\theHfigure}{supp.\arabic{figure}}
\renewcommand{\theHtable}{supp.\arabic{table}}
\renewcommand{\theHalgorithm}{supp.\arabic{algorithm}}
\renewcommand{\theHequation}{supp.\arabic{equation}}
\pdfbookmark[0]{Supplementary Material}{supplementary-material}
\begin{center}
{\Large\bfseries Supplementary Material}
\end{center}
\section{Supplementary methods}
This section describes what SARCache stores, how it decides when to refresh, and how the same residual-reuse rule applies to image and audio--video models. It then gives the proofs and numerical checks that support the main-text analysis.

\begin{table}[t]\centering\fontsize{9}{11}\selectfont
\caption{\textbf{Sampling settings.} Image runs use the single-branch guidance conventions described in the text. H3 retains its native audio--video solver.}
\label{tab:protocol}\setlength{\tabcolsep}{4pt}
\begin{tabular}{lrrr}\toprule
Setting & Output & Steps & Guidance\\\midrule
Qwen-1024 & $1024^2$ & 40 & 1\\
Qwen-2048 & $2048^2$ & 40 & 1\\
Krea-1024 & $1024^2$ & 52 & 0\\
H3 INT8 & $1344\!\times\!768$, 124 frames & 20 & 1\\\bottomrule
\end{tabular}
\end{table}

\subsection{Residual interface and state updates}
A full evaluation runs the entire transformer stack and refreshes the cached residual. In Qwen~\cite{qwen21}, the image input projection maps the current image latents---the compressed image representation---to token embeddings. The residual is the difference between the final transformer features for the target-image tokens and these embeddings. During reuse, SARCache adds the estimated residual to the current embeddings and applies the output normalization and projection layers conditioned on the current timestep. Krea~\cite{krea2} follows the same procedure with its own output head. Both models use a single denoising branch, with guidance settings of 1 for Qwen and 0 for Krea under their respective model conventions.

SARCache keeps two histories for different purposes. Prediction uses the residuals from the two most recent full evaluations, called anchors. A refresh replaces the older anchor, resets the accumulated change used by the controller, and clears the count of consecutive reuse steps. The controller also stores the indicator from the immediately preceding sampling step and updates it at every step. This lets it measure step-to-step changes while the prediction anchors remain fixed between refreshes. Algorithm~\ref{alg:kreafb} gives the complete update order.
\begin{algorithm}[H]
\caption{SARCache image sampling with explicit cache state}
\label{alg:kreafb}
\fontsize{9}{11}\selectfont
\begin{algorithmic}[1]
\Require $x_0$, schedule, condition $c$; gate, $\delta$, $w$, $q$, forecast window $a$
\State Initialize empty residual history; $A\gets0$, $n\gets0$
\For{$i=0,\ldots,N-1$}
  \State Compute $d_i$ ($d_0=0$); $A\gets A+d_i$
  \State Update the adjacent-step indicator reference
  \State $b\gets(i=0)\lor(i=N-1)\lor(i<w)$
  \State $b\gets b\lor(A>\delta)\lor(q>0\land n\geq q)$
  \If{$b$}
    \State $(v_i,e_i,r_i)\gets\mathrm{Full}(x_i,\sigma_i,c)$
    \State Update residual history and full-pair statistics
    \State $\widetilde v_i\gets v_i$; $A\gets0$, $n\gets0$
  \Else
    \State $\widehat r_i\gets\mathrm{Predict}(\text{residual history},i,a)$
    \State $\widetilde v_i\gets H_\theta(E_\theta(x_i)+\widehat r_i,\sigma_i)$
    \State $n\gets n+1$
  \EndIf
  \State $x_{i+1}\gets x_i+(\sigma_{i+1}-\sigma_i)\widetilde v_i$
\EndFor
\State \Return{} decoded $x_N$
\end{algorithmic}
\end{algorithm}

\subsection{Spectral and propagation-rate indicators}
The refresh controller needs an inexpensive signal of how much the current input has changed. Following SeaCache~\cite{seacache}, we first filter the image latent in the frequency domain. For spatial frequency $f$ along one axis, the spectral weighting $S(f)$ and the timestep-dependent filter gain $G_i(f)$ are
\begin{align}
 S(f)&=\frac{1}{|f|^2+\epsilon_f},\\
 G_i(f)&=\frac{\alpha_i S(f)}{\alpha_i^2S(f)+\beta_i^2+\epsilon_f},
 \qquad \alpha_i=1-\sigma_i,\quad \beta_i=\sigma_i,
\end{align}
where $\sigma_i$ is the current noise level and $\epsilon_f=10^{-16}$ stabilizes the denominators. Multiplying the gains for the two spatial axes gives the two-dimensional filter, which is scaled to have mean one whenever its mean is finite and positive. We apply a fast Fourier transform (FFT) to the latent, multiply by this filter, and take the real part of the inverse FFT. The controller compares the filtered latents at adjacent steps. At the initial step, $\alpha_i=0$ can make the filter gain vanish; that step always uses a full evaluation. Filtering uses 32-bit floating-point arithmetic before conversion back to the latent's storage precision. The relative-change calculation uses higher precision. Only the controller input is filtered; the cached residual is unchanged.

An alternative controller follows EasyCache~\cite{easycache}. It estimates how strongly a change in the input embedding affects the model output, then uses this estimate to weight the change between adjacent embeddings. For full evaluations at $k<j$, the output-to-input change ratio $\kappa_j$ and the resulting indicator $d_i^{\rm rate}$ are
\[
 \kappa_j=\frac{\langle|v_j-v_k|\rangle}{\max(\langle|e_j-e_k|\rangle,\epsilon)},
 \qquad
 d_i^{\rm rate}=\frac{\kappa_j\langle|e_i-e_{i-1}|\rangle}{\langle|v_j|\rangle+\epsilon},
\]
Here $e_i$ denotes the input embedding, $v_i$ the full model output, angle brackets the mean absolute value, and $\epsilon=10^{-8}$. The ratio $\kappa_j$ uses the two most recent full evaluations, whereas $e_i-e_{i-1}$ measures the change over one sampling step. The indicator is zero until two full evaluations are available. Thus, the controller stores both the full-evaluation history and the previous-step embedding.

\subsection{H3 implementation and baselines}
For H3~\cite{minimaxh3,comfyh3}, the same residual-reuse rule operates on tokens representing both video and audio. Sea-H3 and SARCache-H3 keep the native video and audio output layers and share a refresh controller. This controller uses timestep-conditioned features from the first transformer block. A three-dimensional SEA filter processes the video features over time and space (stride four, exponent three), while the audio features remain unfiltered. Changes in the video and audio features accumulate separately. A full evaluation refreshes both streams when either accumulated value exceeds the threshold. The audio value is larger in approximately 26\% of SARCache-A controller observations.

The H3 baselines use this interface but cache different quantities. Tea-style holds the latest model output and uses the shared SEA controller instead of the TeaCache-specific probe and polynomial. Taylor extrapolates recent model outputs using Newton finite differences over sampling steps. Easy-H3 holds the output and estimates when to refresh from the raw embedding change weighted by the output-to-input change ratio. The image EasyCache adapter instead caches a hidden residual and recomputes the current output head. These choices define our adaptations of the original methods~\cite{teacache,taylorseer,easycache}.

With caching disabled, the adapter produces exactly the same latents as the unmodified model in 24 comparisons over eight 56-frame prompts and eight comparisons over 124-frame clips. When caching is enabled, the native multistep solver, solver history and audio conversion remain active.

\subsection{Residual geometry and propagation}
\label{sec:theory-details}
We next explain when holding the latest residual can be more accurate than continuing a prediction, and how a local error affects later sampling steps. For the local comparison, all estimates use the same current latent and the same two anchors. The reference is a full evaluation at that current latent, which may differ from the state reached by an uncached run. We assume Euclidean norms, deterministic model evaluations and the prediction rule defined in the main paper.

\paragraph{Proof and interpretation of Proposition 1.}
Let $u=r_i^\star-r_j$ be the actual change from the latest observed residual to the current full residual. Let $v=(r_j-r_k)/(j-k)$ be the change per step estimated from the two anchors. Holding ignores this trend and has error $u$; extending the trend by $b$ steps has error $u-bv$. Expanding the squared norm gives
\[
 \|u-bv\|_2^2=\|u\|_2^2-2b\langle u,v\rangle+b^2\|v\|_2^2.
\]
For $b>0$, holding has no larger squared error exactly when $2\langle u,v\rangle\leq b\|v\|_2^2$. After the window, Clipped uses $b=a$ and Unbounded uses $b=d>a$. Hence the condition with $b=a$ suffices for both comparisons. If $v=0$, all three estimates agree. For $v\ne0$, define the displacement along the historical trend as $c=\langle u,v\rangle/\|v\|_2^2$. The comparison reduces to $c\leq b/2$. Components of $u$ orthogonal to $v$ cancel from the difference in squared errors.

Two cases illustrate the criterion. If the recent trend continues exactly, $u=dv$, Unbounded is exact and holding incurs error $d\|v\|_2$. If the current residual equals the latest anchor, $u=0$, holding is exact and extrapolation incurs error $b\|v\|_2$. Prediction is therefore useful when the historical trend persists, while holding can be better when it does not. Evaluating this criterion requires the current full residual; SARCache instead selects a fixed window before sampling.

\paragraph{Proof and scope of Corollary 1.}
Suppose only the size of the current residual change is bounded: $\|u\|_2\leq R$, with its direction unknown. The triangle inequality gives $\|u-bv\|_2\leq R+b\|v\|_2$. For nonzero $v$, equality holds when the actual change points directly against the predicted trend, $u=-Rv/\|v\|_2$. If $v=0$, the maximum is $R$. More generally, an estimate $r_j+w$ has worst-case error $R+\|w\|_2$, minimized by $w=0$. Thus, holding is the most conservative estimate under this direction-free assumption. The bound is a modeling assumption, not a measured confidence region, and the useful prediction window is still selected empirically.

\paragraph{Proof of Proposition 2.}
The policies start from the same state and cache. Assume they still agree before a step. At a refresh, the same deterministic full evaluation gives the same output and anchors. At a reuse step with one anchor, all policies hold. With two anchors and age $d\leq a$, Finite and Unbounded use $r_j+dv$, while Clipped uses $r_j+\min(d,a)v=r_j+dv$. The outputs and next states therefore remain equal, proving the claim step by step. A shared deterministic controller also receives the same inputs and makes the same refresh decisions. A positive reuse cap $q\leq a$ keeps every reuse step within the window. The setting $q=0$ means no cap, so it provides no such guarantee. This comparison holds the initial randomness and all settings other than the prediction policy fixed.

\paragraph{Proposition 3 (propagation through the sampler).}
The previous results compare errors at one step. To describe their effect on the full sampling trajectory, let $F_i(x)$ be the full model output, $\widetilde x_i$ the cached trajectory and $x_i$ the uncached trajectory, starting from the same state. Assume $F_i$ is $L_i$-Lipschitz over the states considered. At fixed $\widetilde x_i$, assume the output head is $K_i$-Lipschitz in the reconstructed features. These constants bound how strongly changes in the input or hidden features can change the output. Define the local residual error as $\epsilon_i=\|\widehat r_i-r_i^\star(\widetilde x_i)\|_2$ at a reuse step, and set $\epsilon_i=0$ at a full evaluation. With $h_i=|\sigma_{i+1}-\sigma_i|$, Euler sampling satisfies
\begin{align}
 e_{i+1}&\leq(1+h_iL_i)e_i+h_iK_i\epsilon_i,
 \qquad e_i=\|\widetilde x_i-x_i\|_2,\\
 e_N&\leq\sum_{i=0}^{N-1}h_iK_i\epsilon_i
       \prod_{\ell=i+1}^{N-1}(1+h_\ell L_\ell).
\end{align}
An empty product equals one. In the first inequality, $(1+h_iL_i)e_i$ carries forward the error already present in the latent, while $h_iK_i\epsilon_i$ bounds the new error introduced at this step. The second inequality sums these contributions over the sampling trajectory.

\emph{Proof.} Add and subtract $F_i(\widetilde x_i)$ in the difference of the two Euler updates. At the common state, the input embedding is identical and the difference at the head's input is the residual error. Hence $\|\widetilde F_i(\widetilde x_i)-F_i(\widetilde x_i)\|_2\leq K_i\epsilon_i$. Applying the triangle inequality and the Lipschitz bound for $F_i$ gives the first inequality. Repeated substitution from $e_0=0$ gives the sum. A full evaluation introduces no new local residual error, but it does not remove errors already accumulated in the latent.

The bound assumes finite Lipschitz constants over the visited states; we do not estimate their values. The output head can amplify some feature directions more than others. For example, the linear head $\operatorname{diag}(10,1)$ multiplies the first coordinate by 10 and leaves the second unchanged. Residual errors $(0.2,0)$ and $(0,1)$ then produce output errors of norms 2 and 1, reversing their original ordering. This explains why a smaller residual error need not produce a smaller output error. The diagnostic also uses different measures: relative residual L1 and relative output L2, whereas Proposition 1 uses absolute residual L2. The propagation bound concerns latent error under Euler sampling. Extending it to decoded images or LPIPS would require assumptions about the decoder and perceptual metric. H3 uses a different multistep solver.

\subsection{Numerical checks and policy equivalence}
We check these statements numerically as well as analytically. Seeded CPU calculations test the squared-error identity, the case attaining the worst-case bound and the two illustrative examples above. A scalar Euler example checks the propagation bound. We then compare the measured policy equivalences with Proposition 2.

The Qwen refresh schedules begin with eight full evaluations, refresh every $g+1$ steps thereafter, and always evaluate the final step. Their maximum reuse ages are $g$. Table~\ref{tab:theory-audit} shows the two measured equivalences predicted by Proposition 2, evaluated at the precision of the aggregate metrics. The additional $g2$ windows 3 and 4 in the main figure follow from the same proposition.
\begin{table}[H]\centering\small
\caption{Policy equivalence on the development set. Differences are finite window minus Unbounded. Each policy uses 160 samples.}
\label{tab:theory-audit}
\begin{tabular}{lrrrrr}\toprule
Schedule & Maximum reuse age & Window & $\Delta$ LPIPS & $\Delta$ SSIM & $\Delta$ PSNR\\\midrule
$g2$ & 2 & 2 & 0 & 0 & 0\\
$g4$ & 4 & 4 & 0 & 0 & 0\\\bottomrule
\end{tabular}
\end{table}
The diagnostics do not measure the per-step Euclidean inner products in Proposition 1, so they do not estimate how often its condition holds. The proposition provides a local error criterion rather than an empirical activation rate.

\section{Prompts and configurations}
\subsection{Partitions and coverage}
The prompt splits serve different roles: pilot prompts check the implementation, calibration prompts select runtime settings, development prompts select prediction windows, and test prompts evaluate the selected configurations.

The image pool contains 348 prompts: 186 from PartiPrompts~\cite{partiprompts}, 43 from GenEval~\cite{genevalprompts} and 119 authored stress prompts. It is divided into eight pilot, 60 calibration, 80 Qwen-development and 200 test prompts. Krea and Qwen-2048 use prespecified 100-prompt test subsets. The video pool contains 408 prompts: 99 from VBench-1~\cite{vbenchprompts}, 180 from VBench-2~\cite{vbench2} and 129 authored prompts. The reported video experiments use eight pilot, 60 calibration, 40 development and 200 test prompts; the remaining 100 prompts are excluded from these evaluations. The VBench source revision is \texttt{fd18b3d055cb0fc6f066ca90fe2c3c8cbb698490}.

To reduce overlap between splits, we standardize letter case and punctuation and replace digits before comparing prompts. We check exact text matches, shared content words and shared sequences of consecutive words. We also group prompts by category and by their content-word counts, ignoring word order; this groups prompts that describe similar scenarios using the same words. Prompt identifiers, normalized text hashes and these scenario groups are disjoint across the splits. These checks address detectable textual overlap but cannot identify every paraphrase.

Image test runs use seeds 0, 1 and 2, and H3 test runs use seed 0. Development runs use seeds 0 and 1, calibration uses seed 10, and pilot runs use seed 20. Each image configuration has 600 prompt--seed pairs for Qwen-1024 or 300 for the other image settings. Each H3 test configuration has 200 prompt--seed pairs.

\subsection{Calibration and confirmation}
\label{sec:calibration}
Calibration first screens candidate configurations, selects one using 24 prompts, and checks it on 60 calibration prompts. The selected parameters remain fixed during this check and the test evaluation. Bands A and B denote target speedups of $2\times$ and $2.5\times$, respectively, with an allowed runtime range of $\pm5\%$ around the target time. Actual runtimes can fall outside this range on other prompts. This runtime check is separate from the 80-prompt prediction-policy confirmation experiment in Section~\ref{sec:confirmation-protocol}.

Four entries in the main image table were selected outside their calibration bands: EasyCache at Krea-1024 A, TeaCache and EasyCache at Qwen-2048 B, and TeaCache at Krea-1024 B. They are retained with their measured test times. A/B denote the intended calibration groups.

For Qwen-1024 A, a common attainable runtime target is 3.3529\,s, relaxed from 3.1532\,s. SARCache takes 3.569\,s on the calibration check, 6.4\% above this target, and 3.529\,s on the test set. SeaCache takes 3.300\,s and 3.292\,s, respectively. The main comparison uses these measured test runtimes.

For H3, the target times for A and B are 226.8 and 181.4\,s. Easy-H3 takes 257.5\,s during selection and 238.9\,s during the calibration check, both above the A upper limit of 238.14\,s. On the test set, its mean time is 228.4\,s, within the A range of 215.46--238.14\,s. It is therefore shown in test group A while keeping its outside-target calibration status. The reduced-step baseline takes 239.3\,s on the test set, just above the same limit.

\subsection{Forecast windows and reuse caps}
The controller settings determine when to refresh, while the prediction window determines how to use the residual between refreshes. The reuse cap $q$ limits the number of consecutive skipped evaluations; the window $a$ limits how long to extrapolate from the latest anchor.

All six image SARCache configurations use the spatial image-latent SEA indicator and reconstruct the unfiltered residual. The table lists the threshold $\delta$, warmup $w$, reuse cap $q$ and prediction window $a$. ``Permitted'' means that the reuse cap allows a return to holding after the prediction window.
\begin{center}\fontsize{9}{11}\selectfont\begin{tabular}{llrrrrl}\toprule Setting & Band & $\delta$ & Warmup $w$ & Cap $q$ & Window $a$ & Fallback active?\\\midrule
qwen1024 & A & 0.12 & 8 & 2 & 3 & Impossible ($q\leq a$)\\
qwen1024 & B & 0.4 & 8 & 4 & 4 & Impossible ($q\leq a$)\\
qwen2048 & A & 0.18 & 2 & 8 & 2 & Permitted\\
qwen2048 & B & 0.27 & 8 & 6 & 1 & Permitted\\
krea1024 & A & 0.3 & 16 & 4 & 4 & Impossible ($q\leq a$)\\
krea1024 & B & 0.3 & 10 & 4 & 4 & Impossible ($q\leq a$)\\
H3 & A & 0.3162 & 6 & 4 & 3 & 18.18\%\\
H3 & B & 0.3162 & 4 & 8 & 1 & 84.62\%\\
\bottomrule\end{tabular}\end{center}
For Qwen-1024 and Krea, $q\leq a$, so reuse ends before the finite-window fallback can occur. Qwen-2048 permits fallback, but its activation frequency is not measured. For H3, the fractions of eligible reuse steps that return to holding are 0.1818 and 0.8462 at A and B, respectively. A holding-only policy has fraction one without performing prediction.

\section{Metrics and statistical analysis}
All fidelity metrics compare a generated sample with the uncached output for the same prompt and seed. We first define these metrics, then describe how video encoding affects them and how uncertainty is estimated across prompts.

\subsection{Image, temporal and audio metrics}
Image measurements use RGB values in $[0,1]$. LPIPS~\cite{lpips} uses the AlexNet-based metric, version 0.1, with inputs mapped to $[-1,1]$. SSIM~\cite{ssim} uses Gaussian weights with $\sigma=1.5$, channel averaging, population covariance and a data range of 1. PSNR is $10\log_{10}(1/\mathrm{MSE})$ over all RGB pixels, averaged after calculating the score for each sample. Alpha channels are excluded.

For H3, we select 12 approximately evenly spaced frames by rounding their positions to integer frame indices. LPIPS and SSIM are calculated on each selected frame and then averaged. PSNR uses the mean squared RGB error pooled over all selected frames. To compare changes over time, we use every frame decoded from the MP4 file and compute
\[
 E_{\rm temp}=\operatorname{mean}\left|(I_{t+1}-I_t)-(I^{\rm ref}_{t+1}-I^{\rm ref}_t)\right|.
\]
Here $I_t$ and $I_t^{\rm ref}$ are the generated and reference frames at time $t$, with pixel values in $[0,1]$. The temporal metric compares how the two videos change from one frame to the next. For audio, a short-time Fourier transform divides each waveform into overlapping windows and describes the frequencies within each window. Audio distance is the mean absolute difference between the generated and reference log-magnitude spectra, using a Hann window, FFT size 1024, hop 256, no centering and a $10^{-5}$ log offset. These temporal and audio metrics measure agreement with the uncached reference.

\subsection{Video encoding and metric sensitivity}
All 200 reference videos use decoded 8-bit frames. Of the 2,400 generated videos, 342 are evaluated from VAE-decoded 8-bit frames and 2,058 from H.264 MP4 files (YUV420p, CRF 18). SARCache-A has 26 frame-array and 174 MP4-source videos; Sea-A has 48 and 152, respectively. The MP4 videos remain subject to compression effects.

To quantify the effect of compression, we compare scores from decoded MP4 frames with scores from the frames used during generation. Across the 2,058 MP4-source videos, LPIPS increases by 0.002956 on average, with mean absolute change 0.003689 and range $[-0.008435,+0.022859]$. The mean increase is 0.005320 for SARCache-A and 0.003361 for Sea-A. The different shifts show that encoding affects the methods' scores by different amounts. Temporal and audio comparisons use the same MP4 and WAV sources.

\subsection{Paired comparisons and uncertainty}
Each comparison pairs samples with the same prompt and seed. To estimate uncertainty, we draw 10,000 bootstrap samples of prompts with replacement, keeping all seeds of a selected prompt together. The 2.5th and 97.5th percentiles give the 95\% confidence interval. For two-sided tests, the bootstrap distribution is centered at zero to represent the null hypothesis of no mean difference. Random seeds are derived deterministically from comparison labels, with master seeds 20261010 for images and 20261014 for H3.

Because several comparisons are tested together, we adjust their $p$-values using Holm correction~\cite{holm1979}. For the image experiments, the comparison family comprises six SARCache--Sea comparisons across three metrics; for H3, it comprises eight method pairs across three metrics. Temporal and audio tests remain exploratory. The smallest adjusted H3 $p$-values are 0.0024.
\begin{center}\fontsize{9}{11}\selectfont\begin{tabular}{llrrrrr}\toprule Setting & Band & SAR LPIPS & Sea LPIPS & $\Delta$ & 95\% CI & Adjusted $p$\\\midrule
qwen1024 & A & 0.0115 & 0.0225 & -0.0111 & [-0.0119, -0.0103] & 0.0018\\
qwen1024 & B & 0.0496 & 0.0435 & 0.0061 & [0.0040, 0.0082] & 0.0018\\
qwen2048 & A & 0.0261 & 0.0247 & 0.0014 & [0.0005, 0.0023] & 0.0112\\
qwen2048 & B & 0.0693 & 0.0665 & 0.0027 & [-0.0002, 0.0056] & 0.2592\\
krea1024 & A & 0.0492 & 0.0486 & 0.0007 & [-0.0005, 0.0020] & 0.8774\\
krea1024 & B & 0.0570 & 0.0455 & 0.0115 & [0.0068, 0.0163] & 0.0018\\
H3 & A & 0.1866 & 0.3721 & -0.1855 & [-0.1982, -0.1733] & 0.0024\\
H3 & B & 0.3138 & 0.3106 & 0.0033 & [0.0029, 0.0037] & 0.0024\\
\bottomrule\end{tabular}\end{center}
The table reports SARCache minus the corresponding Sea implementation, so a negative LPIPS difference favors SARCache. Confidence intervals describe variation across prompts. Image timing intervals are unavailable from aggregate runtimes. For H3, a ratio of mean times first averages each method's runtime and then divides; a mean paired speedup first computes the speedup for each matched prompt and then averages those ratios. Both summaries are reported, with prompt-level intervals for paired speedups.

\section{Fixed-refresh and configuration experiments}
The following development experiments separate two questions: how the prediction window behaves at fixed refresh steps, and how changes to the controller affect speed and fidelity. The selected windows are then evaluated on the confirmation set in Section~\ref{sec:confirmation-protocol}.

\subsection{Qwen controls}
To compare prediction policies under the same full-evaluation budget, we fix the steps at which each policy runs the full transformer. Counting the first sampling step as zero, the two refresh schedules are
\[
 \mathcal M_{g4}=\{0,\ldots,8,13,18,23,28,33,38,39\},\qquad
 \mathcal M_{g8}=\{0,\ldots,8,17,26,35,39\}.
\]
The schedules use 16 and 13 full evaluations, respectively. Each predictor evolves its own trajectory and updates its anchors only at these positions. Under $g4$, the maximum reuse age is four, and the 160 LPIPS, SSIM and PSNR triplets for window 4 coincide with those for Unbounded. On the development set, the lowest mean LPIPS occurs at windows 3 and 4 for $g4$ and $g8$, respectively.

\subsection{Recalibrated image variants}
The Qwen baseline uses $(\delta,w,q,a)=(0.12,8,2,3)$. Holding, unbounded prediction and the one-step-warmup variant use threshold 0.15 after recalibration. The one-step-warmup variant matches the unbounded variant in its metrics and 160 output images. Since the baseline satisfies $q<a$, removing its finite window alone does not change the predictions. Differences after recalibration therefore also reflect changes to the refresh schedule.

The raw-embedding variant measures change directly in the input embeddings instead of the filtered image latents. It therefore changes both the representation used by the controller and the filtering operation. The variant without a reuse cap uses threshold 0.11 and exceeds its target runtime by 8.2\% in the calibration check. Each variant uses 160 development samples. These results describe the combined effects of the changed settings and their resulting refresh schedules.

\begin{table}[H]\centering\fontsize{9}{11}\selectfont
\caption{\textbf{Recalibrated Qwen-1024 variants.} Development set, 80 prompts $\times$ two seeds. The changed gate uses raw embeddings, so both filtering and probe domain change.}
\label{tab:ablation}\setlength{\tabcolsep}{4pt}
\begin{tabular}{lrr}\toprule
Variant & Time (s)$\downarrow$ & LPIPS$\downarrow$\\\midrule
Frozen SARCache-A & 3.503 & 0.0109\\
Hold & 3.273 & 0.0232\\
Unbounded linear & 3.273 & 0.0137\\
Raw embedding gate & 3.422 & 0.0167\\
No reuse cap  & 3.578 & 0.0122\\
One-step warmup & 3.272 & 0.0137\\
\bottomrule\end{tabular}
\vspace{2pt}\parbox{\columnwidth}{\fontsize{8}{10}\selectfont Thresholds were recalibrated. The configuration without a reuse cap missed its calibration budget. Unbounded and one-step-warmup outputs are pixel-identical.}
\end{table}

\section{Controlled experiments and system evaluation}
\label{sec:new-evidence}
We now evaluate the selected prediction policies, examine their local errors, and measure speed and fidelity across operating points. The final experiments test transfer to Krea and H3 and quantify runtime and memory use.

\subsection{Confirmation protocol and statistical precision}
\label{sec:confirmation-protocol}
The confirmation experiment tests the windows selected on the development set without retuning them: $a=3$ for $g4$ and $a=4$ for $g8$.

The confirmation set contains 80 prompts in eight categories of ten prompts each, with seeds 0 and 1. Two prompts, \texttt{cnf\_0032} and \texttt{cnf\_0033}, also appeared in the development data. The primary analysis includes all 80 prompts; a separate sensitivity analysis excludes these two overlapping prompts.

Each schedule gives 160 paired LPIPS measurements, stored to five decimal places. We use the prompt-level bootstrap procedure described above: 10,000 resamples, 95\% percentile intervals and two-sided tests centered on zero mean difference. Holm correction covers the six policy comparisons~\cite{holm1979}. Rounding changes an arm mean by at most $5\times10^{-6}$ and a paired mean difference by at most $10^{-5}$, and can also affect $p$-values. The reported statistics use these rounded measurements.

\begin{table}[H]\centering\small
\caption{\textbf{Confirmation on all 80 prompts.} Statistics use LPIPS measurements rounded to five decimal places. Each prompt contributes two seeds.}
\begin{tabular}{llrrrr}\toprule Mask & Comparator & Finite mean & Comparator mean & $\Delta$ [95\% CI] & $p_{\rm H}$\\\midrule
g4 & Hold & 0.04334 & 0.05328 & -0.0099 [-0.0116, -0.0085] & 0.0006\\
g4 & Unbounded & 0.04334 & 0.04603 & -0.0027 [-0.0037, -0.0017] & 0.0006\\
g4 & Clipped & 0.04334 & 0.04455 & -0.0012 [-0.0020, -0.0004] & 0.0031\\
g8 & Hold & 0.07424 & 0.08892 & -0.0147 [-0.0161, -0.0134] & 0.0006\\
g8 & Unbounded & 0.07424 & 0.10492 & -0.0307 [-0.0334, -0.0279] & 0.0006\\
g8 & Clipped & 0.07424 & 0.08742 & -0.0132 [-0.0149, -0.0114] & 0.0006\\
\bottomrule\end{tabular}\end{table}

\begin{table}[H]\centering\small
\caption{\textbf{Sensitivity analysis: 78 prompts.} Statistics use LPIPS measurements rounded to five decimal places. Each prompt contributes two seeds.}
\begin{tabular}{llrrrr}\toprule Mask & Comparator & Finite mean & Comparator mean & $\Delta$ [95\% CI] & $p_{\rm H}$\\\midrule
g4 & Hold & 0.04335 & 0.05336 & -0.0100 [-0.0117, -0.0085] & 0.0006\\
g4 & Unbounded & 0.04335 & 0.04588 & -0.0025 [-0.0036, -0.0015] & 0.0006\\
g4 & Clipped & 0.04335 & 0.04443 & -0.0011 [-0.0019, -0.0003] & 0.0092\\
g8 & Hold & 0.07433 & 0.08901 & -0.0147 [-0.0161, -0.0133] & 0.0006\\
g8 & Unbounded & 0.07433 & 0.10490 & -0.0306 [-0.0334, -0.0278] & 0.0006\\
g8 & Clipped & 0.07433 & 0.08750 & -0.0132 [-0.0150, -0.0113] & 0.0006\\
\bottomrule\end{tabular}\end{table}

\begin{table}[H]\centering\small\caption{\textbf{Per-pair fidelity comparisons.} Counts where Finite has higher LPIPS. Denominator 160 per mask.}\begin{tabular}{lrrr}\toprule Mask & vs Hold & vs Unbounded & vs Clipped\\\midrule
g4 & 12 & 49 & 64\\g8 & 0 & 4 & 12\\\bottomrule\end{tabular}\end{table}

The sensitivity analysis repeats the comparison after removing the two prompts that overlap with development data. This leaves 78 prompts, with removal determined by overlap rather than by performance. Per-sample results use Finite minus the comparator's LPIPS, so negative values favor Finite.

\subsection{Refresh schedules and prediction rules}
To vary the length of reuse, we run the full transformer for the first eight steps, refresh every $g+1$ steps thereafter, and always evaluate the final step. For $g\in\{2,4,6,8,10\}$, the Qwen schedule is $\mathcal M_g=\{0,\ldots,7\}\cup\{8+k(g+1):k\in\mathbb Z_{\geq0},\ 8+k(g+1)<40\}\cup\{39\}$. These schedules use 20, 16, 14, 13 and 12 full evaluations. They replace the online refresh decisions so that all policies have the same scheduled full evaluations. Each policy still evolves its own latent state, recomputes the current input projection and output head, and updates its anchors only at full evaluations. With one anchor, all policies hold the observed residual. With two anchors, Clipped stops extending its forecast after age $a$:
\[
\widehat r_i^{\rm clip}=r_j+\frac{\min(i-j,a)}{j-k}(r_j-r_k).
\]
At $g2$, windows 2, 3, 4 and infinity are analytically equivalent. Window 2 and Unbounded are measured directly; the displayed values for windows 3 and 4 follow from Proposition 2. At $g4$, window 4 and Unbounded also coincide. The confirmation comparison instead uses window 3 for $g4$, allowing Finite and Clipped to differ after the window.

The operating-point study uses $q=6>a=3$, allowing a return to holding before the next refresh. The frequency of this transition is not measured.

\subsection{Local errors along sampling trajectories}
The local diagnostic asks how the four residual estimates differ when evaluated at the same current state. We generate sampling trajectories using Hold and Unbounded; each trajectory supplies the states and anchor history for the comparison and is called a \emph{carrier}. At selected reuse steps, an extra full evaluation provides the reference without changing the carrier state. All four estimates are evaluated against that reference. The diagnostic covers 3,264 reuse steps, grouped into 64 cells by schedule, carrier, sampling phase and reuse age. Group means are weighted by their step counts. Relative residual L1 error divides the sum of absolute residual errors by the sum of absolute reference-residual values. Relative output L2 error divides the output-error norm by the reference-output norm. Diagnostic evaluations are excluded from speed measurements. These step-level aggregates provide descriptive means rather than prompt-level confidence intervals.

\begin{figure}[H]\centering
\includegraphics[width=\textwidth]{\manuscriptroot 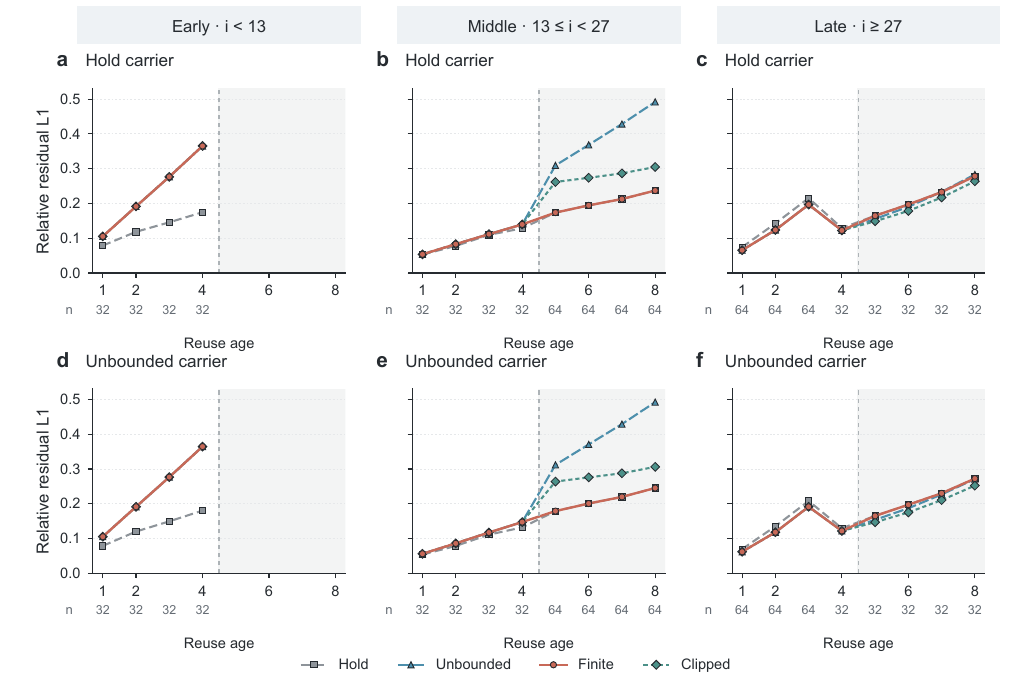}
\caption{\textbf{Phase- and carrier-specific residual errors at $g8$.} Each point is a mean at the displayed reuse age; the numbers below each axis give the corresponding step counts. Sampling phases are defined by step index: early $i<13$, middle $13\leq i<27$, late $i\geq27$. Missing phase--age combinations are not extrapolated. Anchor spacing and noise level also vary.}\label{fig:phase-residual}
\end{figure}
\begin{figure}[H]\centering
\includegraphics[width=\textwidth]{\manuscriptroot 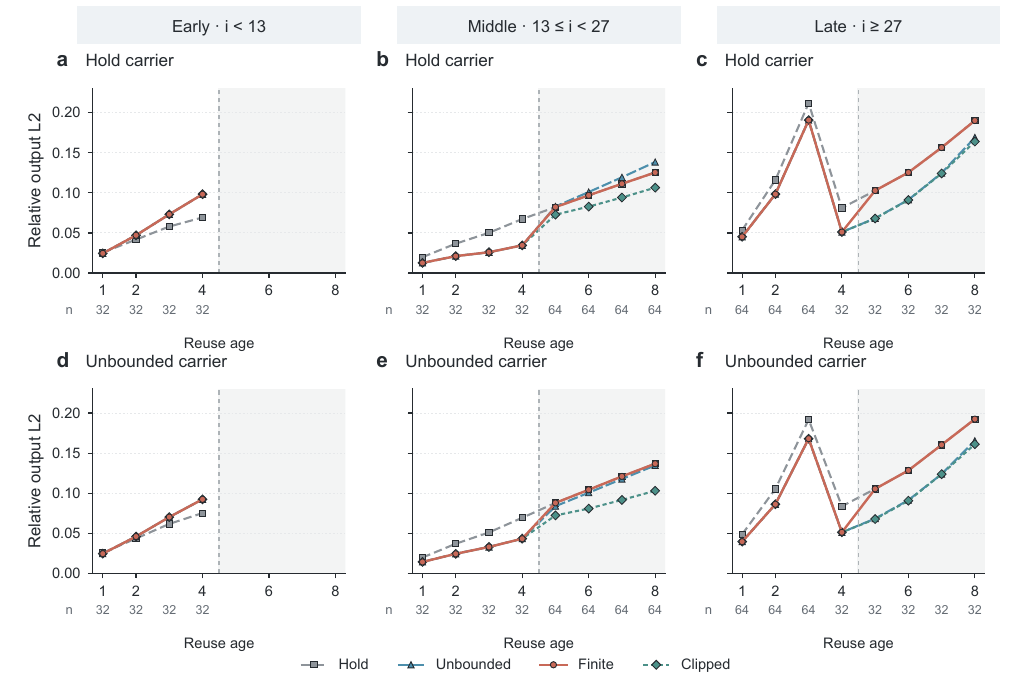}
\caption{\textbf{Output-space errors for the same diagnostic cells.} These plots compare model outputs after applying the current output head. Because the head weights residual directions differently, the ordering of residual L1 errors can differ from that of output L2 errors. Final-image LPIPS also depends on the subsequent sampling steps.}
\end{figure}

\subsection{Complete measured operating points}
The fixed-schedule experiments isolate the prediction rule. To measure practical speed and fidelity, we also evaluate five operating points for each method with its own refresh settings. A time ratio $T/T_{\rm ref}$ is the method's runtime divided by its uncached reference runtime; smaller ratios mean faster generation. Calibration selects thresholds that bring this ratio closest to the target. After the 24-prompt stage, a configuration is within tolerance when the absolute difference is at most 0.05. Table~\ref{tab:e2-all} reports all 25 configurations at their measured runtimes. Taylor uses second-order output prediction and varies the scheduled number of full evaluations.

\begingroup\small\setlength{\tabcolsep}{4pt}
\begin{longtable}{lrrrrrrlc}
\caption{\textbf{Qwen-1024 operating points.} Speedup is mean reference time divided by mean method time. Target and Actual give the target and measured time ratios $T/T_{
m ref}$. ``Cal.'' is the calibration status (F=frozen, O=off-band). ``Test'' indicates whether $|T/T_{\rm ref}-t_{\rm target}|>0.05$ (Y=yes). Calibration and test statuses are reported separately. LPIPS intervals and PSNR means are calculated across samples; one PSNR mean is $+\infty$.}\label{tab:e2-all}\\
\toprule Method & Time (s) & Speedup & Target & Actual & LPIPS [95\% CI] & PSNR & Cal. & Test\\\midrule\endfirsthead
\toprule Method & Time (s) & Speedup & Target & Actual & LPIPS [95\% CI] & PSNR & Cal. & Test\\\midrule\endhead
SARCache & 2.329 & 2.697 & 0.40 & 0.371 & 0.07642 [0.07391, 0.07889] & 30.352 & F & --\\
SARCache & 2.636 & 2.383 & 0.45 & 0.420 & 0.04012 [0.03877, 0.04147] & 33.457 & F & --\\
SARCache & 3.399 & 1.848 & 0.55 & 0.541 & 0.01257 [0.01210, 0.01304] & 38.569 & F & --\\
SARCache & 4.005 & 1.569 & 0.65 & 0.637 & 0.00570 [0.00548, 0.00592] & 41.732 & F & --\\
SARCache & 4.617 & 1.361 & 0.75 & 0.735 & 0.00317 [0.00305, 0.00329] & 44.079 & F & --\\
Taylor & 2.608 & 2.409 & 0.40 & 0.415 & 0.19807 [0.18428, 0.21161] & 21.270 & F & --\\
Taylor & 2.912 & 2.157 & 0.45 & 0.464 & 0.20299 [0.19012, 0.21619] & 20.821 & F & --\\
Taylor & 3.527 & 1.781 & 0.55 & 0.561 & 0.12679 [0.11626, 0.13726] & 24.430 & F & --\\
Taylor & 4.139 & 1.518 & 0.65 & 0.659 & 0.15319 [0.14292, 0.16379] & 22.306 & F & --\\
Taylor & 4.749 & 1.323 & 0.75 & 0.756 & 0.11006 [0.10273, 0.11725] & 24.104 & F & --\\
EasyCache & 2.489 & 2.518 & 0.40 & 0.397 & 0.05062 [0.04787, 0.05363] & 30.909 & F & --\\
EasyCache & 2.897 & 2.163 & 0.45 & 0.462 & 0.03314 [0.03116, 0.03531] & 32.738 & F & --\\
EasyCache & 3.405 & 1.841 & 0.55 & 0.543 & 0.02041 [0.01900, 0.02193] & 34.856 & F & --\\
EasyCache & 4.076 & 1.538 & 0.65 & 0.650 & 0.01058 [0.00978, 0.01150] & 37.904 & F & --\\
EasyCache & 4.872 & 1.287 & 0.75 & 0.777 & 0.00471 [0.00424, 0.00524] & $+\infty$ & F & --\\
SeaCache & 1.920 & 3.265 & 0.40 & 0.306 & 0.09786 [0.09458, 0.10112] & 26.919 & O & Y\\
SeaCache & 2.216 & 2.828 & 0.45 & 0.354 & 0.06819 [0.06508, 0.07131] & 28.711 & O & Y\\
SeaCache & 2.785 & 2.251 & 0.55 & 0.444 & 0.03270 [0.03103, 0.03439] & 33.204 & O & Y\\
SeaCache & 3.274 & 1.914 & 0.65 & 0.522 & 0.01387 [0.01323, 0.01453] & 37.532 & O & Y\\
SeaCache & 4.170 & 1.503 & 0.75 & 0.665 & 0.00452 [0.00430, 0.00473] & 42.243 & O & Y\\
TeaCache & 2.172 & 2.885 & 0.40 & 0.347 & 0.33497 [0.32070, 0.34932] & 17.635 & F & Y\\
TeaCache & 2.569 & 2.439 & 0.45 & 0.410 & 0.29106 [0.27703, 0.30498] & 18.470 & F & --\\
TeaCache & 3.050 & 2.055 & 0.55 & 0.487 & 0.21718 [0.20419, 0.23007] & 20.514 & O & Y\\
TeaCache & 3.874 & 1.618 & 0.65 & 0.618 & 0.21375 [0.20052, 0.22713] & 20.593 & F & --\\
TeaCache & 4.823 & 1.299 & 0.75 & 0.770 & 0.17156 [0.15819, 0.18519] & 22.239 & F & --\\
\bottomrule\end{longtable}
\endgroup

Each configuration uses 200 prompts and three seeds. At target time ratios of 0.55 for SARCache, 0.65 for SeaCache and 0.55 for EasyCache, paired comparisons over 600 samples give mean LPIPS differences of $-0.00130$ (SARCache minus SeaCache; 95\% CI $[-0.00183,-0.00078]$) and $-0.00783$ (SARCache minus EasyCache; $[-0.00922,-0.00663]$). These comparisons are exploratory: the operating points were selected after examining the curves and have different measured runtimes. This study evaluates reference fidelity and does not include CLIP scores.

\subsection{Krea transfer}
To test whether the selected window transfers to another image model, we apply $a=3$ to Krea without selecting a new window. The experiment uses 52 sampling steps, 40 prompts and two seeds. As in Qwen, the schedule starts with eight full evaluations, refreshes every $g+1$ steps, and includes the final step: $\mathcal M_g=\{0,\ldots,7\}\cup\{8+k(g+1):k\in\mathbb Z_{\geq0},\ 8+k(g+1)<52\}\cup\{51\}$. This gives 18 full evaluations for $g4$ and 14 for $g8$. Five prompts entered through an alternative selection rule, and independence from development data is not established for the entire set. The table gives rounded mean LPIPS values without confidence intervals.
\begin{table}[H]\centering
\caption{\textbf{Krea transfer, mean LPIPS.} Smaller is closer to the reference. Finite and Clipped both use $a=3$.}\label{tab:krea-transfer}
\begin{tabular}{lrrrr}\toprule
Schedule / full evaluations & Hold & Finite & Clipped & Unbounded\\\midrule
$g4$ / 18 & 0.2106 & 0.1000 & \textbf{0.0880} & 0.0902\\
$g8$ / 14 & 0.4013 & 0.3454 & 0.2258 & \textbf{0.1736}\\\bottomrule
\end{tabular}
\end{table}

\subsection{Runtime and memory}
Alongside image fidelity, we measure the time spent on cache operations. The Qwen cost experiment uses 16 calibration prompts, two seeds and five repetitions, giving 160 timing observations per configuration and protocol. Each implementation uses its own uncached reference. Standard deviations combine differences across prompts, seeds and repetitions. The cache-operation timer includes the prediction-window decision and the work performed when reusing the residual. For SARCache A/B, this combined work averages approximately 0.24\,ms per recorded operation.

Peak allocated GPU memory is the largest amount of GPU memory occupied by tensors during a run, reported in GiB ($1\,\mathrm{GiB}=2^{30}$ bytes). The uncached model and SARCache A/B each round to 36.86\,GiB. At this precision, the peak measurement does not distinguish the added cache storage. Memory reserved by the GPU allocator and the cache storage alone are not measured separately.

\subsection{H3 prediction-window evaluation}
\label{sec:h3-repair}
Finally, we test the prediction-window rule in joint audio--video generation. The H3 development experiment compares six policies under two refresh schedules, with 40 prompts and two seeds, giving 960 samples. Both schedules use eight full evaluations. Under $g4$, window 4 and Unbounded have identical LPIPS for all 80 matched samples, as predicted by Proposition 2.

The two H3 schedules are $\{0,1,2,3,4,9,14,19\}$ and $\{0,1,2,3,4,8,13,19\}$. The longest runs of skipped evaluations are four and five steps, respectively. These schedules are labeled $g4$ and $g8$ in the tables; their explicit step positions define the comparison.

\begin{table}[H]\centering\small\caption{\textbf{H3 development LPIPS.} Both masks executed eight full calls, with 40 prompts and two seeds per cell.}\begin{tabular}{lrr}\toprule Policy & $g4$ mean [95\% CI] & $g8$ mean [95\% CI]\\\midrule
Hold & 0.2043 [0.1861, 0.2234] & 0.2026 [0.1844, 0.2218]\\
Window 1 & 0.2061 [0.1872, 0.2265] & 0.2046 [0.1866, 0.2235]\\
Window 2 & 0.2130 [0.1936, 0.2331] & 0.2140 [0.1953, 0.2337]\\
Window 3 & 0.2339 [0.2129, 0.2560] & 0.2696 [0.2475, 0.2934]\\
Window 4 & 0.3344 [0.3103, 0.3589] & 0.2806 [0.2578, 0.3047]\\
Unbounded & 0.3344 [0.3101, 0.3596] & 0.2969 [0.2743, 0.3197]\\
\bottomrule\end{tabular}\end{table}
Means and 95\% prompt-cluster intervals use all 960 samples, keeping the two seeds of each prompt together. Hold has the lowest mean under both schedules.

The development comparison fixes refresh steps to study prediction. Table~\ref{tab:video} instead evaluates H3 system speed and fidelity on 200 test prompts with seed 0, using the video sources described in the metric protocol. Request time includes denoising, video and audio decoding, and data transfers and model offloading within the request. It excludes initial model loading and media writing.
\begin{table}[H]
\centering\fontsize{9}{11}\selectfont
\caption{\textbf{H3 INT8 deployment at frozen operating points.} Each row uses 200 prompts and seed zero, at $1344\times768$, 124 frames, 24 fps. Cache arms retain 20 solver steps. Metrics use the mixed-source video evaluation described in the supplementary evaluation protocol.}
\label{tab:video}
\setlength{\tabcolsep}{6pt}
\begin{tabular*}{\textwidth}{@{\extracolsep{\fill}}llrrrrrr@{}}\toprule
Implementation & Band & Time (s)$\downarrow$ & Speed$\uparrow$ & LPIPS$\downarrow$ & SSIM$\uparrow$ & PSNR$\uparrow$ & $E_{\rm temp}\downarrow$\\\midrule
Uncached & ref. & 441.1 & 1.00$\times$ & ref. & ref. & ref. & ref.\\
\midrule
\textbf{SARCache-H3} & \multirow{5}{*}{A} & 222.9 & 1.98$\times$ & \underline{0.1866} & \underline{0.7569} & \underline{22.37} & \underline{0.0277}\\
Sea-H3 &  & 230.2 & 1.92$\times$ & 0.3721 & 0.5685 & 16.59 & 0.0400\\
Tea-style output hold &  & 230.5 & 1.91$\times$ & 0.3733 & 0.5679 & 16.56 & 0.0400\\
Taylor output predictor &  & 235.1 & 1.88$\times$ & 0.5151 & 0.4449 & 13.01 & 0.0537\\
Easy-H3 &  & 228.4 & 1.93$\times$ & \textbf{0.1651} & \textbf{0.7948} & \textbf{24.25} & \textbf{0.0249}\\
\midrule
\textbf{SARCache-H3} & \multirow{4}{*}{B} & 182.3 & 2.42$\times$ & 0.3138 & 0.6236 & 18.12 & 0.0361\\
Sea-H3 &  & 183.5 & 2.40$\times$ & \textbf{0.3106} & \textbf{0.6264} & \textbf{18.23} & \underline{0.0360}\\
Tea-style output hold &  & 181.2 & 2.43$\times$ & \underline{0.3122} & \underline{0.6250} & \underline{18.17} & \textbf{0.0359}\\
Taylor output predictor &  & 180.2 & 2.45$\times$ & 0.6886 & 0.3551 & 11.64 & 0.0742\\
\midrule
Reduced steps (10) & adj. & 239.3 & 1.84$\times$ & 0.4899 & 0.5022 & 14.60 & 0.0395\\
\midrule
SAR fixed $g4$ & \multirow{2}{*}{fixed} & 199.7 & 2.21$\times$ & 0.2514 & 0.6966 & 20.37 & 0.0312\\
SAR fixed $g8$ &  & 199.5 & 2.21$\times$ & 0.2885 & 0.6695 & 19.38 & 0.0323\\
\bottomrule\end{tabular*}
\vspace{3pt}\parbox{\textwidth}{\fontsize{8}{10}\selectfont Bold and underline mark the best and second-best displayed fidelity means within each test group. Ties share a rank. Speed is the ratio of mean reference and candidate times. Sea-H3 caches a packed-stack residual. Tea-style and Taylor rows use the shared SEA gate with output holding or output extrapolation. These baselines adapt the original methods to H3. Easy-H3 and the reduced-step arm fall outside their calibration bands (Sec.~\ref{sec:calibration}). Easy-H3 is displayed with A because it is inside the test A band of 215.46--238.14\,s and has lower LPIPS than SARCache-A.}
\end{table}

\end{document}